\documentclass[conference]{IEEEtran}
\IEEEoverridecommandlockouts

\usepackage[T1]{fontenc}
\usepackage[utf8]{inputenc}
\usepackage{cite}
\usepackage{amsmath,amssymb,amsfonts}
\usepackage{graphicx}
\usepackage{booktabs}
\usepackage{multirow}
\usepackage{url}
\usepackage{xcolor}
\usepackage{microtype}
\usepackage{flushend}
\usepackage[hidelinks]{hyperref}

\graphicspath{{figures/}}

\newcommand{\R}{\mathbb{R}}
\newcommand{\E}{\mathbb{E}}
\newcommand{\cvar}{\mathrm{CVaR}^{+}_{0.90}}

\begin{document}

\title{Damage Is All You Need:\\Mechanism-Informed Decision Optimization\\under Aggregate Observability in ARAM}

\author{
\IEEEauthorblockN{Shixun Ji}
\IEEEauthorblockA{\texttt{2498495080@qq.com}}
}

\maketitle

\begin{abstract}
In \textit{League of Legends} ARAM: Mayhem, damage-contest players seek to maximize champion damage dealt across three coupled decisions: selecting one champion from an $n$-champion bench, purchasing an ordered Top-3 core item build, and drafting four rounds of roguelike augments under a two-reroll budget. Because public portals publish only aggregate statistics rather than per-match joint damage logs, standard win-rate and pick-rate guides systematically favor utility-heavy options. We formulate this setting as \textit{decision support under aggregate observability} and build a reproducible three-stage framework strictly on frozen public telemetry from Patches~26.21--26.24. Stage~1 audits multi-bench champion selection across $n \in \{2,\dots,10\}$, achieving $+14.33\%$ damage lift over win-rate guides at $n=5$ driven primarily by objective alignment. Stage~2 pairs mechanism-informed bilinear ridge factorization with aggregate-supervised mechanism scoring and Lv8/12/16 progressive combat itemization. Our bilinear model significantly improves 5-fold cross-validation over global means with $p=5.6\times 10^{-7}$ and lifts unseen-augment menu accuracy by $+4.47$ percentage points. Mechanism scoring spans $99.6\%$ semantic coverage and $44.3\%$ numerical parameter coverage, achieving $R^2=0.608$ and $r=0.782$ when predicting real Patch~26.24 damage across all $173$ champions, while revealing Top-3 build phase transitions in $22.0\%$ of champions and $41.4\%$ of marksmen. Stage~3 solves 4-round reroll allocation via exact piecewise Bellman dynamic programming and risk-seeking exponential utility. Across $69{,}200$ paired games per policy on a unified Pareto-consistent objective, our solver reaches $+4.85$ mean damage Z-score and $+7.24$ $\cvar$, outperforming a globally tuned constant threshold at $+4.78$ and a no-reroll baseline at $+3.79$, and ships with a real-time CLI advisor.
\end{abstract}


\section{Introduction}

Multiplayer Online Battle Arena, or MOBA, decision-support research has predominantly focused on maximizing match win probability in standard five-versus-five drafts and itemization \cite{lee2022draftrec,hitar2023lol,araujo2022ht4rec,horst2024draft}. In \textit{League of Legends} ARAM: Mayhem, however, players face a high-variance tactical environment characterized by a shared random bench of $n$ champions, accelerated gold income, and four sequential rounds of three-choice roguelike augments spanning Silver, Gold, and Prismatic rarities with a shared budget of $R=2$ rerolls. A prominent real-world player objective in this mode is \textit{damage-contest play}: maximizing total champion damage dealt and team damage share rather than purely optimizing defensive win rate.

\begin{figure*}[t]
    \centering
    \includegraphics[width=0.98\textwidth]{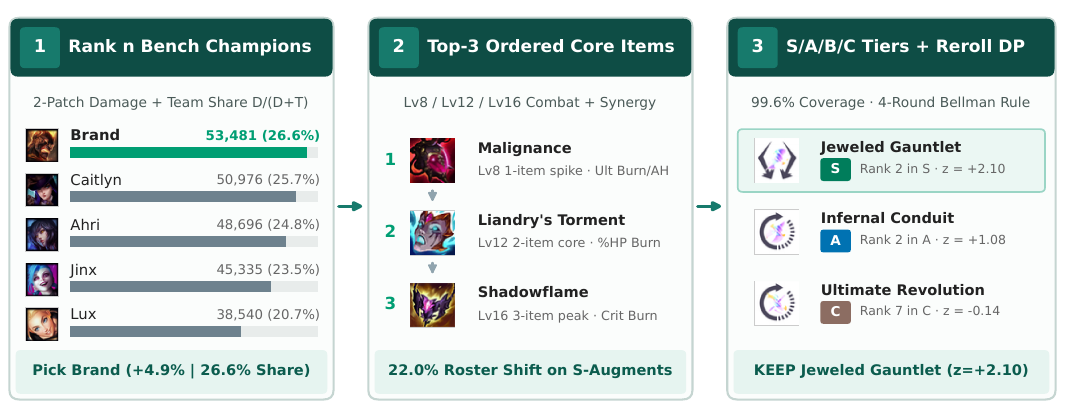}
    \caption{Overview of the practical three-stage damage-oriented decision workflow on a live 5-champion bench comprising Brand, Caitlyn, Ahri, Jinx, and Lux alongside four allies: Thresh, Lulu, Malphite, and Vi. Stage~1 selects Brand, $+4.9\%$ ahead of Caitlyn with $26.6\%$ expected team damage share, rather than higher-win-rate Ahri at $52.1\%$ WR. Stage~2 outputs Brand's ordered Top-3 core items---\textit{Malignance} $\to$ \textit{Liandry's Torment} $\to$ \textit{Shadowflame}---over Lv8/12/16 combat curves. Stage~3 ranks offered augments via $99.6\%$ semantic-coverage S/A/B/C tiers and exact 4-round Bellman DP reroll thresholds.}
    \label{fig:pipeline}
\end{figure*}

Translating this objective into actionable pre-game and in-game advice requires solving the coupled three-stage pipeline illustrated in Fig.~\ref{fig:pipeline}:
\begin{enumerate}
    \item \textbf{Stage 1: Champion Selection.} Choose the highest expected-damage champion from $n$ available bench options, converting damage into an interpretable expected team-share display given the four allied champions.
    \item \textbf{Stage 2: Ordered Core Items.} Output an ordered Top-3 core item sequence $1 \to 2 \to 3$ aligned with realistic mid-to-late-game power spikes and adaptive to build-defining augments.
    \item \textbf{Stage 3: S/A/B/C Augment Tiers and Reroll Control.} Assign every augment within each rarity pool an ordered S/A/B/C tier tailored to the chosen champion, together with exact round- and budget-dependent \textsc{Keep}/\textsc{Reroll} thresholds.
\end{enumerate}

Solving this pipeline strictly from existing public telemetry introduces a general statistical and optimization problem that we term \textbf{Decision Support under Aggregate Observability}. Public portals such as \textit{Mayhem:Meta}\footnote{\url{https://mayhemmeta.com/}, frozen archive accessed December~2026.} and \textit{ARAM Augments}\footnote{\url{https://aramaugments.com/}, frozen archive accessed December~2026.} publish multi-patch champion-level damage tables, pair-level champion--augment win rates and pick volumes, and ordered 3-item build win rates, while \textit{CommunityDragon}\footnote{\url{https://raw.communitydragon.org/latest/}, client build 16.24.1, accessed December~2026.} exposes exact champion kit ratios, item stats, and augment numerical parameters. Crucially, no public endpoint releases match-level joint tuples $(\text{champion}, \text{build}, \text{augment}_1, \dots, \text{augment}_4, \text{damage})$. Na\"ively repurposing win-rate or pick-rate leaderboards fails systematically because enchanters, crowd-control tanks, and survival augments drive high win rates while depressing damage output. Conversely, ad-hoc manual rules leave over $80\%$ of the augment catalog unmodeled and ignore sequential reroll budgeting and build--augment coupling.

In this paper, we bridge practical player utility and transparent statistical modeling strictly within the frozen public aggregate data boundary. Our work centers on three consolidated contributions:
\begin{itemize}
    \item \textbf{Decision Support under Aggregate Observability.} We formalize the three-stage damage-oriented decision problem under incomplete aggregate telemetry, explicitly characterizing identifiable versus non-identifiable targets through an ecological non-identifiability counterexample and a monotonicity analysis of team damage share. We further conduct exact combinatorial out-of-time bench evaluations for $n \in \{2,3,5,8,10\}$ against strong single-patch damage baselines.
    \item \textbf{Mechanism-Informed Multi-Stage Ranking and Build Phase Transitions.} We combine a parsimonious bilinear ridge synergy estimator, \textsc{Mech-Bilinear-Ridge}, with aggregate-supervised cross-champion mechanism associations and Lv8/12/16 progressive combat itemization. We validate synergy prediction through 5-fold cross-validation with uncertainty estimates, full residual rank ablations for $d \in \{0,\dots,16\}$, and cold-start splits for unseen champions and augments. Our explicit, sensitivity-tested augment scoring function achieves $99.6\%$ semantic coverage and $44.3\%$ numerical coverage, explains $R^2=0.608$ with $r=0.782$ of real Patch~26.24 damage across $173$ champions, and uncovers Top-3 build phase transitions in $22.0\%$ of champions and $41.4\%$ of marksmen.
    \item \textbf{Budget-Constrained Sequential Augment Optimization.} Moving beyond static S/A/B/C tier lists, we solve 4-round augment drafting under a global $R=2$ reroll budget via exact piecewise Bellman dynamic programming, \textsc{DP-Mean}, and risk-seeking exponential-utility control, \textsc{DP-ExpUtil}, evaluated by upper-tail $\cvar$. Benchmarked against six same-budget heuristics and unified with the Damage-vs.-Win-Rate Pareto frontier on an identical additive 4-round objective across $69{,}200$ simulated matches per policy, exact DP isolates genuine state-dependent allocation gains and ships with a reproducible CLI advisor and Top-15 visual reference sheet.
\end{itemize}

\section{Related Work}

\subsection{MOBA Analytics, Draft, and Item Recommendation}
Recent quantitative decision-support research in MOBA esports spans match-outcome forecasting, draft composition, and sequential itemization. Hitar-Garc{\'i}a et al.~\cite{hitar2023lol} benchmarked machine learning pipelines for pregame \textit{League of Legends} outcome prediction, while Christiansen et al.~\cite{christiansen2022dota} deployed live causal effect estimation for win-probability tracking in \textit{Dota 2}. For pre-game champion selection, Lee et al.~\cite{lee2022draftrec} introduced \textsc{DraftRec} using personalized collaborative filtering for win-oriented drafting, and Horst et al.~\cite{horst2024draft} investigated team-composition draft recommendations in \textit{League of Legends}. For in-game itemization, Araujo et al.~\cite{araujo2022ht4rec} proposed hierarchical transformers for group-aware sequential MOBA item recommendation. Unlike prior works that assume match-level trajectories and optimize binary win probability, our setting targets continuous damage-oriented play strictly from aggregate public telemetry and couples champion selection, ordered itemization, and budgeted augment rerolling.

\subsection{Cold-Start Collaborative Filtering and Aggregate Supervision}
Estimating noisy or missing champion--augment win-rate lifts under high sparsity and newly released augments connects directly to side-information and cold-start recommendation. Huang et al.~\cite{huang2023aldi} introduced aligning distillation to bridge warm behavioral embeddings and content features for cold-start items, while Ganh{\"o}r et al.~\cite{ganhor2024sibrar} modeled cold-start and missing-modality recommendation through shared side-information representations. Learning instance- or component-level rankings from group-level summaries also relates closely to modern learning from aggregate observations and label proportions~\cite{zhang2022llp,wei2023aggregate,busafekete2023llp}. Respecting the statistical non-identifiability of aggregate summaries, we strictly distinguish cross-champion mechanism associations from within-champion causal treatment effects, using cross-champion associations as domain-grounded scoring priors rather than claiming individual-match causal identification.

\subsection{Risk-Sensitive Dynamic Programming and Tail Control}
Budgeted augment rerolling across rounds of escalating rarity is a finite-horizon sequential decision problem where damage-contest players frequently seek upper-tail ``high-roll'' outcomes. Recent risk-sensitive Markov Decision Process literature highlights subtle theoretical challenges in optimizing static tail metrics such as Conditional Value-at-Risk, or CVaR: Hau et al.~\cite{hau2023dp} proved that standard risk-augmented dynamic programming decompositions for static CVaR can be inherently suboptimal, while Lim and Malik~\cite{lim2022distributional}, Bastani et al.~\cite{bastani2022regret}, and Wang et al.~\cite{wang2023cvar} analyzed convergence, distributional operators, and near-minimax sample complexity for CVaR control. Motivated by these structural findings, we pair exact expected-value Bellman DP with a tractable Markovian risk-seeking exponential-utility surrogate and evaluate upper-tail performance directly via $\cvar$.

\section{Problem Formulation, Identifiability, and Dataset}

\subsection{Three-Stage Decision Problem Under Aggregate Observability}
Let $\mathcal{H}$ denote the $173$-champion roster, $\mathcal{A}$ the $235$ observed augments partitioned into rarity strata $r(a) \in \{\text{Silver}, \text{Gold}, \text{Prismatic}\}$, and $\mathcal{B}_h$ the set of observed ordered 3-item core builds $b = (i_1, i_2, i_3)$ for champion $h \in \mathcal{H}$.

\textbf{Stage 1: Bench Selection.} Given an observed bench $S \subseteq \mathcal{H}$ of size $n$ and four allied champions $\mathcal{T} \subset \mathcal{H} \setminus S$, select $h^\star \in S$ maximizing next-patch expected damage $D_h$, accompanied by the champion-mean team damage share:
\begin{equation}
\mathrm{Share}(h \mid \mathcal{T}) = \frac{D_h}{D_h + \sum_{j \in \mathcal{T}} D_j}.
\label{eq:share}
\end{equation}

\textbf{Stage 2: Ordered Core Items.} For the chosen champion $h^\star$ and acquired augment set $\mathcal{A}_t$, initially empty at $t=0$, select an ordered 3-item sequence $b^\star = (i_1, i_2, i_3) \in \mathcal{B}_{h^\star}$ maximizing multi-stage combat output, augment--item synergy, and build viability.

\textbf{Stage 3: Ordered S/A/B/C Tiers and Reroll Control.} Across four augment rounds $t \in \{1,2,3,4\}$ with rarity schedule $(r_1, r_2, r_3, r_4)$ and remaining reroll budget $r \in \{0,1,2\}$, the player observes a random 3-augment menu $M_t \subset \mathcal{A}_{r_t}$ without replacement. The system outputs an ordered S/A/B/C tier assignment for every $a \in \mathcal{A}_{r_t}$ tailored to $h^\star$, together with a policy $\pi_t(M_t, r) \in \{\textsc{Keep}, \textsc{Reroll}\}$ optimizing cumulative 4-round damage score or upper-tail high-roll ceiling.

\subsection{Identifiability Boundary and Team-Share Monotonicity}
Operating strictly on public aggregate telemetry establishes two explicit mathematical boundaries that guide our modeling and claims.

\textbf{Remark 1: Ecological Non-Identifiability of Augment Damage Lift.}
Suppose champion $h$ exhibits aggregate mean damage $D_h = 50{,}000$ across two equally picked augments $a_1$ and $a_2$, each chosen $50\%$ of the time. The distinct latent within-champion damage pairs $(D_{h,a_1}, D_{h,a_2}) \in \{(60\text{k}, 40\text{k}),\; (40\text{k}, 60\text{k}),\; (50\text{k}, 50\text{k})\}$ all satisfy $0.5 D_{h,a_1} + 0.5 D_{h,a_2} = 50{,}000$ yet imply conflicting optimal choices. Consequently, within-champion causal damage increments of individual augments are \textit{non-identifiable} from champion-level mean damage alone. Stage~1 next-patch damage $D_h$ and Stage~2a pair win-rate lift $y_{h,a}$ are directly identifiable and audited on real held-out labels, whereas Stage~2b combines cross-champion mechanism associations, deterministic client mechanics, and pair viability as a structured proxy rather than a causal treatment-effect estimator.

\textbf{Remark 2: Monotonicity and Jensen's Inequality in Team Share.}
Let $C = \sum_{j \in \mathcal{T}} D_j > 0$. Differentiating Eq.~\eqref{eq:share} yields $\partial \mathrm{Share}(h \mid \mathcal{T}) / \partial D_h = C / (D_h + C)^2 > 0$. Hence
\[
\arg\max_{h \in S} \mathrm{Share}(h \mid \mathcal{T}) = \arg\max_{h \in S} D_h,
\]
meaning allied compositions do not alter the optimal bench ranking; rather, Eq.~\eqref{eq:share} translates raw champion damage into a team-contextualized share estimate for lobby decision-making. Moreover, because $x \mapsto x/(x+T)$ is nonlinear, $\E[D_h/(D_h+T)] \neq \E[D_h]/(\E[D_h]+\E[T])$; our Stage~1 team-share analysis therefore measures simulated champion-mean team share rather than realized match-level share variance.

\subsection{Frozen Multi-Source Telemetry Archive}
To ensure strict reproducibility using only existing public telemetry, we freeze and cross-align four sources at client patch 26.24, Data Dragon 16.24.1, accessed in December~2026:
\begin{enumerate}
    \item \textbf{Multi-Patch Champion Panel.} From \textit{Mayhem:Meta}, we collect four EUW snapshots spanning Patches~26.21--26.24 across all $173$ champions, recording 10 aggregate metrics per snapshot including win rate, pick rate, kills, deaths, assists, mean damage dealt $D_h$, kill participation, CS, CC score, and turret damage.
    \item \textbf{Champion--Augment Synergy Matrix.} Combining \textit{Mayhem:Meta} and \textit{ARAM Augments} yields $23{,}084$ observed pairs across $173$ champions and $235$ augments, of which $22{,}911$ contain valid win-rate and match-count telemetry, giving pair win rate $w_{h,a}$, sample size $n_{h,a}$, and rarity stratum.
    \item \textbf{Ordered Build Catalog.} The archive covers $1{,}410$ ordered 3-item builds across $168$ champions with two or more observed builds and $863$ catalog items, including build win rates and pick counts.
    \item \textbf{Game-Client Static Mechanics.} From \textit{CommunityDragon}, we extract complete base and growth stats and spell scaling ratios for all $173$ champions, ARAM balance modifiers $m_h^{\text{dmg}}$ and $m_h^{\text{taken}}$, and numerical \texttt{dataValues} for augment definitions.
\end{enumerate}

We strictly distinguish two coverage metrics across the $235$ observed augments. Combining structured client fields and deterministic effect parsing over $17$ combat mechanisms---$13$ offensive channels $\mathcal{M}_{\text{off}}$ including \texttt{ad\_amp}, \texttt{ap\_amp}, \texttt{ability\_haste}, \texttt{crit\_spell}, \texttt{burn\_dot}, \texttt{mana\_scaling}, \texttt{burst\_proc}, \texttt{on\_hit}, \texttt{attack\_speed\_convert}, \texttt{tank\_burn}, \texttt{hp\_to\_ad}, \texttt{melee\_convert}, and \texttt{ad\_to\_ap}, plus $4$ utility/defensive channels $\mathcal{M}_{\text{def}}$ covering \texttt{hp\_stack}, \texttt{shield\_heal\_amp}, \texttt{move\_speed}, and \texttt{item\_haste}---achieves \textbf{$99.57\%$ semantic mechanism coverage} across $234$ of $235$ augments. Direct client numerical parameter parsing via \texttt{dataValues} achieves \textbf{$44.26\%$ numerical coverage} across $104$ of $235$ augments.

\section{Methodology}

\subsection{Stage 1: Multi-Bench Champion Selection and Team Share}
\begin{figure*}[t]
    \centering
    \includegraphics[width=0.96\textwidth]{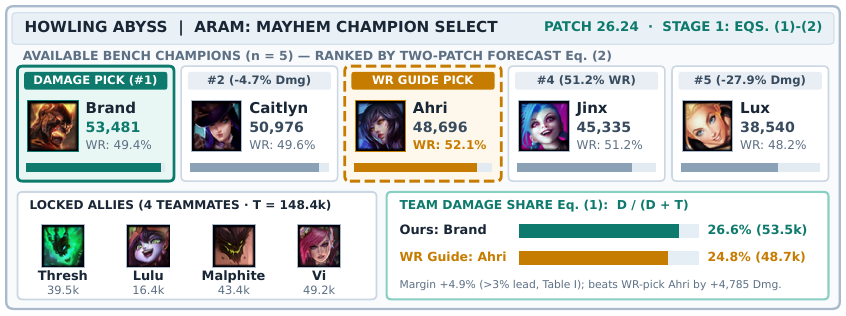}
    \caption{In-game Stage~1 champion-select decision view on a live 5-champion Howling Abyss bench alongside four locked allies with combined damage $T = 148{,}411$. Standard win-rate guides select Ahri at $52.1\%$ WR, whereas our two-patch damage estimator in Eq.~\eqref{eq:twopatch} and team-share display in Eq.~\eqref{eq:share} select Brand at $53{,}481$ forecast damage, $26.6\%$ team share, and a clear $+4.9\%$ lead over Caitlyn.}
    \label{fig:game_champ}
\end{figure*}

Because champion mean damage exhibits strong cross-patch persistence, we score each candidate champion $h \in S$ using the recency-weighted two-patch geometric estimator:
\begin{equation}
\hat{D}_h = D_{h, t-1}^{0.75} \, D_{h, t-2}^{0.25},
\label{eq:twopatch}
\end{equation}
where $t-1$ and $t-2$ denote the two preceding snapshots, Patches~26.23 and 26.22 when auditing Patch~26.24. Given locked allies $\mathcal{T}$, Eq.~\eqref{eq:share} displays the estimated team damage share $\widehat{\mathrm{Share}}(h \mid \mathcal{T})$ alongside the top-two bench margin $\Delta(S) = (\hat{D}_{(1)} - \hat{D}_{(2)}) / \hat{D}_{(2)}$ as a close-call confidence indicator, illustrated in Fig.~\ref{fig:game_champ}.

To evaluate Stage~1 without Monte Carlo sampling noise across arbitrary bench sizes $n \in \{2,3,5,8,10\}$, we exploit an exact order-statistic identity: sorting the $N=173$ champions in ascending order of score $s(h)$, the champion at rank $i \in \{0,\dots,N-1\}$ is chosen in exactly $\binom{i}{n-1}$ of all $\binom{N}{n}$ benches. Summing over $i$ yields exact realized Patch~26.24 damage, oracle regret, and top-1 hit rate over up to $\binom{173}{10} = 5.08 \times 10^{15}$ benches in closed form.

\subsection{Stage 2a: Mechanism-Informed Bilinear Ridge Factorization}
Observed champion--augment win-rate lifts $y_{h,a} = w_{h,a} - w_h^{\text{base}}$ exhibit severe heteroscedasticity, with $n_{h,a}$ spanning fewer than $20$ to over $10{,}000$ games, and $43.6\%$ matrix sparsity across the $173 \times 235$ grid. Weighting each observed pair by inverse-variance confidence $c_{h,a} = \frac{n_{h,a}}{n_{h,a} + m_0}$ with $m_0 = 150$, we model $y_{h,a}$ via a mechanism-informed bilinear ridge predictor, \textsc{Mech-Bilinear-Ridge}, optionally augmented with low-rank collaborative residuals, \textsc{Mech-WMF}:
\begin{equation}
\hat{y}_{h,a} = \mu + b_h + b_a + \boldsymbol{\theta}_a^\top \mathbf{z}_a + \mathbf{x}_h^\top \mathbf{W} \mathbf{z}_a + \mathbf{u}_h^\top \mathbf{v}_a,
\label{eq:mechwmf}
\end{equation}
where $b_h$ and $b_a$ are empirical-Bayes shrinkage biases with prior strength $m_b = 20$, $\mathbf{x}_h \in \R^{p_h}$ encodes champion mechanism tags, role indicators, melee/mana flags, and ARAM modifiers, $\mathbf{z}_a \in \R^{17}$ is the augment's multi-hot mechanism vector, $\boldsymbol{\theta}_a$ provides cold-start main effects for unseen augments, $\mathbf{W} \in \R^{p_h \times 17}$ is a ridge-regularized bilinear interaction matrix, and $\mathbf{u}_h, \mathbf{v}_a \in \R^d$ are optional rank-$d$ residual factors fit by alternating weighted ridge regression:
\begin{equation}
\begin{aligned}
\min_{\Theta} &\sum_{(h,a)\in\Omega} c_{h,a} \big(y_{h,a} - \hat{y}_{h,a}\big)^2 \\
&+ \lambda_W \|\mathbf{W}\|_F^2 + \lambda_{uv} \big(\|\mathbf{U}\|_F^2 + \|\mathbf{V}\|_F^2\big).
\end{aligned}
\label{eq:wmf_obj}
\end{equation}
In our downstream pipeline, we adopt the parsimonious $d=0$ \textsc{Mech-Bilinear-Ridge} specification with $\mathbf{u}_h=\mathbf{v}_a=\mathbf{0}$ and $\lambda_W = 80$ because it preserves full cold-start generalization to unseen champions and unseen augments, while Section~\ref{sec:exp1} quantifies the exact residual rank ablation across $d \in \{0,2,4,8,12,16\}$. For observed pairs, posterior viability lift blends empirical lift with the model prior via empirical Bayes: $\hat{y}^{\text{EB}}_{h,a} = c_{h,a} y_{h,a} + (1 - c_{h,a}) \hat{y}_{h,a}$.

\subsection{Stage 2b: Aggregate-Supervised Mechanism Scoring and Progressive Combat Modeling}
Because win-rate lift $\hat{y}^{\text{EB}}_{h,a}$ conflates offensive damage amplification with defensive survivability, we learn cross-champion mechanism associations directly from realized Patch~26.24 champion mean damage $D_h$. Specifically, for each champion $h \in \mathcal{H}$, we construct the $21$-dimensional standardized feature vector $\tilde{\boldsymbol{\phi}}_h \in \R^{21}$ comprising the $17$ binary champion mechanism tags $\mathbf{x}^{\text{mech}}_h \in \{0,1\}^{17}$, three build-weighted item stat densities---normalized AD/AP, penetration/crit, and armor/MR/heal-shield power averaged across observed routes in $\mathcal{B}_h$---and Riot's ARAM damage modifier $m_h^{\text{dmg}}$. Fitting ridge regression with $\alpha = 25$ on log-damage yields:
\begin{equation}
\begin{aligned}
\log D_h &= \beta_0 + \boldsymbol{\beta}^\top \tilde{\boldsymbol{\phi}}_h + \varepsilon_h, \\
\hat{\boldsymbol{\beta}} &= (\tilde{\boldsymbol{\Phi}}^\top \tilde{\boldsymbol{\Phi}} + 25\mathbf{I})^{-1}\tilde{\boldsymbol{\Phi}}^\top \mathbf{y}_{\log D}.
\end{aligned}
\label{eq:assoc}
\end{equation}
Per Remark~1, $\hat{\boldsymbol{\beta}}$ captures cross-champion statistical associations rather than within-champion causal elasticities; it cleanly separates high-damage mechanisms from low-damage utility mechanisms without hand-tuned sign assumptions.

\begin{figure*}[t]
    \centering
    \includegraphics[width=0.96\textwidth]{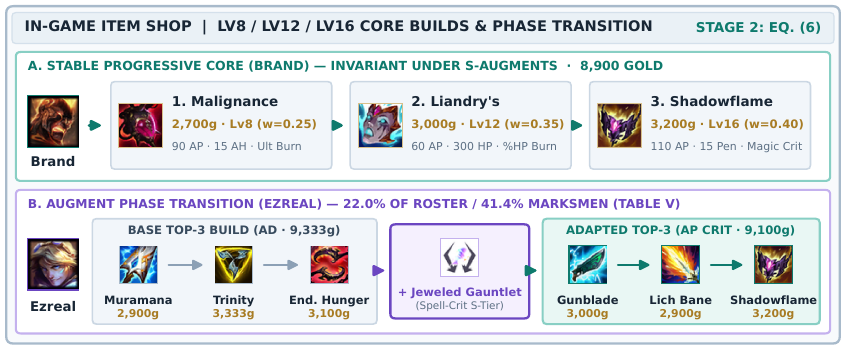}
    \caption{In-game Stage~2 item-shop view connecting progressive combat scoring in Eq.~\eqref{eq:prog} with augment-conditioned build adaptation. Panel~A: Brand's ordered Top-3 core items weighted at $0.25$, $0.35$, and $0.40$ across Lv8, Lv12, and Lv16 remain stable under S-tier augments at $8{,}900$ gold. Panel~B: Acquiring S-tier Prismatic \textit{Jeweled Gauntlet} triggers an optimal Top-3 build phase transition on Ezreal from AD/bruiser at $9{,}333$ gold to AP spell-crit at $9{,}100$ gold, representative of $22.0\%$ of champions and $41.4\%$ of marksmen in Table~\ref{tab:cases}.}
    \label{fig:game_item}
\end{figure*}

\textbf{Progressive Combat Itemization.} To rank ordered Top-3 core builds $b = (i_1, i_2, i_3) \in \mathcal{B}_h$ realistically across mid-to-late-game power spikes rather than a fixed Level-18 snapshot, we evaluate expected log-combat output across three level-and-slot checkpoints with exact weights $0.25$, $0.35$, and $0.40$:
\begin{equation}
\begin{aligned}
\mathrm{DPS}_{\text{prog}}(h, b) ={}& 0.25\,\overline{\log\mathrm{Comb}}_{8}(h, i_1) \\
& + 0.35\,\overline{\log\mathrm{Comb}}_{12}(h, i_{1:2}) \\
& + 0.40\,\overline{\log\mathrm{Comb}}_{16}(h, i_{1:3}),
\end{aligned}
\label{eq:prog}
\end{equation}
where $\overline{\log\mathrm{Comb}}_L(h, i_{1:k})$ averages $\log \mathrm{Comb}_L$ over three target archetypes: squishy poke over $5\text{s}$ against $2{,}000\text{ HP}$, $65\text{ AR}$, and $50\text{ MR}$ at $0.45$ access; balanced teamfight over $10\text{s}$ against $3{,}200\text{ HP}$, $110\text{ AR}$, and $85\text{ MR}$ at $0.72$ access; and heavy frontline over $15\text{s}$ against $4{,}800\text{ HP}$, $185\text{ AR}$, and $140\text{ MR}$ at $0.85$ access. Within each scenario, $\mathrm{Comb}_L(h, i_{1:k}) = m_h^{\text{dmg}}\,(D_{\text{AA}} + D_{\text{spell}} + D_{\text{proc}})$ computes level-$L$ champion base and growth stats plus parsed item stats---including \textit{Rabadon's} $+30\%$ AP, \textit{Overlord's Bloodmail} HP-to-AD conversion, \textit{Seraph's} and \textit{Muramana} mana scaling, \textit{Infinity Edge} crit amplification, \textit{Shadowflame} execute spell-crit, and burn, \textit{Heartsteel}, and \textit{Hydra} procs---applies exact \textit{League of Legends} resistance mitigation $100 / (100 + R_{\text{eff}})$, and scales cast counts by $1 + \mathrm{AH}/100$. When a player holds active augments $\mathcal{A}_t$, candidate builds $b \in \mathcal{B}_h$ are ranked by
\[
\begin{aligned}
U_{\text{build}}(h, b \mid \mathcal{A}_t) ={}& (1{-}\lambda_b)\big[3(\mathrm{DPS}_{\text{prog}}(h,b){-}8.5) \\
& + 4\,\mathrm{Syn}(b, \mathcal{A}_t)\big] + \lambda_b \,\Delta w_{h,b}/2.5,
\end{aligned}
\]
with $\lambda_b = 0.25$, build win-rate lift $\Delta w_{h,b}$, and mechanism-overlap synergy $\mathrm{Syn}(b, \mathcal{A}_t)$ capturing build-defining triggers such as \texttt{crit\_spell} with \textit{Shadowflame} or \textit{IE}, \texttt{burn\_dot} with \textit{Liandry's} or \textit{Blackfire}, \texttt{hp\_stack} with \textit{Heartsteel} or \textit{Bloodmail}, and \texttt{mana\_scaling} with \textit{Seraph's}, \textit{RoA}, or \textit{Muramana}. Fig.~\ref{fig:game_item} contrasts Brand's invariant burn-and-crit core against Ezreal's sharp AD-to-AP phase transition upon acquiring \textit{Jeweled Gauntlet}.

\textbf{Explicit Augment Damage Scoring Function.} For full reproducibility, we specify the exact scoring equation mapping champion $h$ and augment $a$ to damage score $S^{\text{dmg}}_{h,a}$. First, define positive mechanism weights $g_m = 0.5 + 8.0\max(0, \hat{\beta}_m)$ for each offensive channel $m \in \mathcal{M}_{\text{off}}$ and compute champion--augment offensive alignment $A_{h,a} = \sum_{m \in \mathcal{M}_{\text{off}}} g_m\, x^{\text{mech}}_{h,m}\, z_{a,m}$. Second, let $q^{\text{off}}_a = \sum_{j=1}^{6} q_{a,j} \ge 0$ sum the six clipped offensive numerical signals parsed from \texttt{dataValues}---damage amp, haste, attack speed, crit chance, scaling ratio, and base proc damage---setting $q^{\text{off}}_a = 0$ when unavailable. Third, let $\mathbb{I}^{\text{def}}_a \in \{0,1\}$ indicate purely defensive or utility augments with no offensive tags and $q^{\text{off}}_a \le 0.05$, let $\mathbb{I}^{\text{hp2d}}_h \in \{0,1\}$ indicate HP-to-damage scaling champions such as Sett, Dr.\ Mundo, Cho'Gath, and Sion, and let $v_{h,a} = \sigma\big(0.35\,(\hat{y}^{\text{EB}}_{h,a} + 2.5)\big)$ denote mild sigmoid viability calibration preventing unplayable zero-uptime traps. The explicit score is:
\begin{equation}
\begin{aligned}
S^{\text{dmg}}_{h,a} ={}& 0.55\,A_{h,a} + 0.45\,q^{\text{off}}_a + 1.40\,\mathbb{I}^{\text{hp2d}}_h z_{a,\text{hp}} \\
& - 0.85\,\mathbb{I}^{\text{def}}_a\big(1 - \mathbb{I}^{\text{hp2d}}_h z_{a,\text{hp}}\big) + 0.55\,(v_{h,a} - 0.5).
\end{aligned}
\label{eq:sdmg}
\end{equation}
To ensure unit-free comparability across rarities and with win-rate lift, both $S^{\text{dmg}}_{h,a}$ and $\hat{y}^{\text{EB}}_{h,a}$ are Z-standardized within every $(h, r)$ rarity pool to obtain $Z^{\text{dmg}}_{h,a}$ and $Z^{\text{wr}}_{h,a}$. Within each rarity pool, augments are assigned ordered tiers: \textbf{S} for the top $10\%$ with $n_{h,a} \ge 30$, \textbf{A} for top $10\%$--$30\%$, \textbf{B} for top $30\%$--$65\%$, and \textbf{C} for the bottom $35\%$, retaining exact continuous rank inside each tier.

\subsection{Stage 3: Exact Piecewise Bellman Reroll DP and Risk-Seeking Control}
A static S/A/B/C list identifies the best augment inside a given 3-choice menu, but cannot decide \textit{when to spend a scarce reroll}. We formulate the 4-round draft across five realistic rarity schedules---including the canonical Silver$\to$Gold$\to$Gold$\to$Prismatic progression and mixed-opener lobbies---with global budget $r \in \{0,1,2\}$ as a finite-horizon Markov Decision Process~\cite{hau2023dp,wang2023cvar}. Let $v_{(0)} \le \dots \le v_{(M-1)}$ denote the sorted scores $Z^{\text{dmg}}_{h,a}$ in round $t$'s rarity pool of size $M \ge 3$, and let $X_t = \max_{a \in M_t} Z^{\text{dmg}}_{h,a}$ be the best offered augment on a uniform 3-option draw without replacement, which follows the exact order-statistic PMF $P(X_t = v_{(m)}) = \binom{m}{2} / \binom{M}{3}$ for $m \ge 2$.

\begin{figure*}[t]
    \centering
    \includegraphics[width=0.96\textwidth]{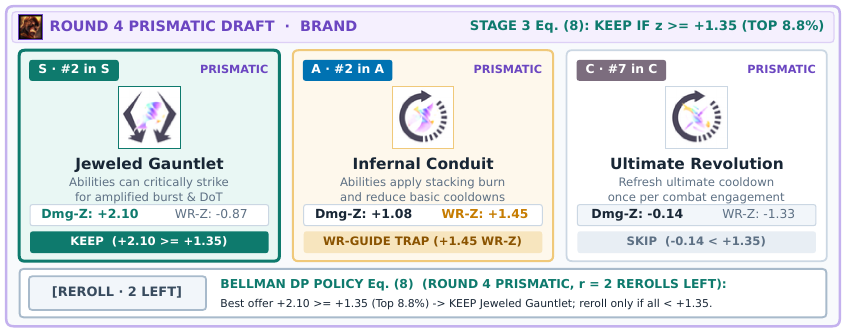}
    \caption{In-game Stage~3 Prismatic augment-draft interface for Brand at Round~4 with $r=2$ rerolls remaining, operationalizing the piecewise Bellman optimality rule in Eq.~\eqref{eq:bellman}. Mechanism-informed scoring assigns \textit{Jeweled Gauntlet} S~\#2 at $z=+2.10$, flags \textit{Infernal Conduit} as a win-rate guide trap with $+1.45$ WR-Z versus $+1.08$ Dmg-Z, and issues an immediate \textsc{Keep} decision because $+2.10 \ge \theta_4(2) = +1.35$, corresponding to the top $8.8\%$ of the Prismatic pool.}
    \label{fig:game_augment}
\end{figure*}

Under the standard independent-redraw assumption for a spent reroll and terminal condition $V_5(r) = 0$, the exact piecewise Bellman optimality recursion separates the zero-budget boundary from $r \ge 1$:
\begin{equation}
\begin{aligned}
V_t(0) &= \E_{X_t}\!\left[g_\eta(X_t) + V_{t+1}(0)\right], \\
V_t(r) &= \E_{X_t}\!\left[\max\!\big(g_\eta(X_t) + V_{t+1}(r),\; V_t(r{-}1)\big)\right], \quad r \ge 1,
\end{aligned}
\label{eq:bellman}
\end{equation}
with monotone increasing per-round utility $g_\eta(x)$. Setting $\eta = 0$ gives linear expected-value optimization $g_0(x) = x$, denoted \textsc{DP-Mean}. Because the right-hand side is monotone in $X_t$, exact backward induction yields a closed-form state-dependent keep threshold $\theta_t(r) = g_\eta^{-1}\big(V_t(r{-}1) - V_{t+1}(r)\big)$: \textsc{Keep} iff $X_t \ge \theta_t(r)$, else \textsc{Reroll}. Fig.~\ref{fig:game_augment} maps Eq.~\eqref{eq:bellman} onto Brand's Round~4 Prismatic draft screen.

To support ceiling-seeking ``high-roll'' play while retaining exact Markovian tractability~\cite{hau2023dp}, we define \textbf{Risk-Seeking Exponential-Utility DP}, \textsc{DP-ExpUtil}, using convex exponential utility with $\eta = 0.65$ during backward induction, and evaluate upper-tail performance strictly via upper-tail Conditional Value-at-Risk, $\cvar$~\cite{lim2022distributional,wang2023cvar}:
\begin{equation}
\begin{aligned}
g_\eta(x) &= \frac{e^{\eta x} - 1}{\eta}, \\
\cvar(X) &= \min_{\xi \in \R}\!\left[\xi + \frac{1}{1 - 0.90}\,\E\big[(X - \xi)_+\big]\right].
\end{aligned}
\label{eq:exputil_cvar}
\end{equation}
We emphasize that exponential utility $g_\eta$ is a tractable risk-seeking surrogate rather than exact CVaR dynamic programming, and we verify its upper-tail improvement directly via $\cvar$ in Section~\ref{sec:exp3}. Finally, replacing $Z^{\text{dmg}}_{h,a}$ in Eq.~\eqref{eq:bellman} at $\eta=0$ with the scalarized score
\begin{equation}
J_\lambda(h, a) = (1 - \lambda)\, Z^{\text{dmg}}_{h,a} + \lambda\, Z^{\text{wr}}_{h,a}, \quad \lambda \in [0, 1],
\label{eq:pareto}
\end{equation}
traces the Damage-versus-Win-Rate Pareto frontier on the exact same additive 4-round objective $\sum_{t=1}^4 Z^{\text{dmg}}_{h,a_t}$ and schedule distribution as our policy benchmark.

\section{Experimental Results}

All experiments are executed on the frozen multi-source archive from Patches~26.21--26.24 with strict out-of-time or 5-fold cross-validation splits and zero test leakage.

\subsection{Stage 1: Multi-Bench Champion Selection and Team-Share Simulation}
Table~\ref{tab:stage1} reports exact combinatorial out-of-time evaluation, ranking via Patches~26.22--26.23 and auditing on realized Patch~26.24 damage, across bench sizes $n \in \{2,3,5,8,10\}$. It includes the strong single-patch \textsc{Latest-Damage} baseline alongside \textsc{Pick-Rate} and \textsc{Win-Rate}, plus the $50{,}000$-draw champion-mean team damage share simulation.

\begin{table}[t]
\centering
\caption{Stage~1 Out-of-Time Champion Selection, Patch~26.23$\to$26.24, Across Bench Sizes $n$ and Champion-Mean Team Share over 50k Draws}
\label{tab:stage1}
\footnotesize
\setlength{\tabcolsep}{2.8pt}
\renewcommand{\arraystretch}{1.08}
\resizebox{\columnwidth}{!}{%
\begin{tabular}{@{}clrrrr@{}}
\toprule
\textbf{$n$} & \textbf{Policy} & \textbf{Mean Dmg} & \textbf{Regret} & \textbf{Hit (\%)} & \textbf{vs.\ WR} \\
\midrule
\multirow{4}{*}{$2$} & Pick-Rate & 47,427 & 4,238 & 52.51 & $-0.53\%$ \\
 & Win-Rate & 47,681 & 3,984 & 58.99 & --- \\
 & Latest-Damage (26.23) & 51,653 & 12.3 & 97.55 & $+8.33\%$ \\
 & \textbf{Two-Patch Geom} & \textbf{51,653} & \textbf{12.4} & \textbf{97.55} & \textbf{$+8.33\%$} \\
\midrule
\multirow{4}{*}{$3$} & Pick-Rate & 47,739 & 5,729 & 36.93 & $-0.51\%$ \\
 & Win-Rate & 47,983 & 5,485 & 45.67 & --- \\
 & Latest-Damage (26.23) & 53,447 & 21.5 & 95.80 & $+11.39\%$ \\
 & \textbf{Two-Patch Geom} & \textbf{53,447} & \textbf{21.2} & \textbf{95.86} & \textbf{$+11.39\%$} \\
\midrule
\multirow{4}{*}{$5$} & Pick-Rate & 48,218 & 7,139 & 23.49 & $-0.36\%$ \\
 & Win-Rate & 48,390 & 6,966 & 32.87 & --- \\
 & Latest-Damage (26.23) & 55,321 & 35.0 & 93.57 & $+14.32\%$ \\
 & \textbf{Two-Patch Geom} & \textbf{55,323} & \textbf{33.6} & \textbf{93.74} & \textbf{$+14.33\%$} \\
\midrule
\multirow{3}{*}{$8$} & Win-Rate & 48,977 & 7,937 & 23.00 & --- \\
 & Latest-Damage (26.23) & 56,862 & 52.1 & 91.57 & $+16.10\%$ \\
 & \textbf{Two-Patch Geom} & \textbf{56,864} & \textbf{50.0} & \textbf{91.77} & \textbf{$+16.10\%$} \\
\midrule
\multirow{3}{*}{$10$} & Win-Rate & 49,343 & 8,273 & 18.78 & --- \\
 & Latest-Damage (26.23) & 57,552 & 63.8 & 90.50 & $+16.64\%$ \\
 & \textbf{Two-Patch Geom} & \textbf{57,554} & \textbf{62.3} & \textbf{90.64} & \textbf{$+16.64\%$} \\
\midrule
\multicolumn{6}{@{}l}{\textbf{Simulated Champion-Mean Team Share: $n=5$ bench + 4 allies, 50k draws}} \\
 & \textbf{Policy} & \textbf{Mean (\%)} & \textbf{P90 (\%)} & \multicolumn{2}{r}{\textbf{$P(\widehat{\text{Share}}\ge 25\%)$}} \\
\cmidrule(lr){2-6}
 & Pick-Rate & 20.44 & 24.14 & \multicolumn{2}{r}{6.13\%} \\
 & Win-Rate & 20.43 & 24.48 & \multicolumn{2}{r}{7.21\%} \\
 & Latest-Damage (26.23) & 22.82 & 25.69 & \multicolumn{2}{r}{15.03\%} \\
 & \textbf{Two-Patch Geom} & \textbf{22.82} & \textbf{25.69} & \multicolumn{2}{r}{\textbf{15.02\%}} \\
\bottomrule
\end{tabular}%
}
\end{table}

Two clear findings emerge. First, the penalty of following standard win-rate or pick-rate guides widens monotonically with bench size: at $n=5$ across $1.22 \times 10^9$ benches, damage-aligned selection yields $+14.33\%$ higher expected damage---$+6{,}933$ damage per game with only $33.6$ oracle regret---expanding to $+16.64\%$ at $n=10$. Comparing against the strong \textsc{Latest-Damage} baseline, where \textsc{Two-Patch Geom} edges $55{,}321.4$ to $55{,}322.8$ for $\Delta = +1.44$ damage and $+0.17$ percentage points in hit rate at $n=5$, transparently confirms that this gain stems overwhelmingly from \textit{objective alignment}, with two-patch geometric smoothing providing slight cross-patch stability. Margin calibration across all $1.22 \times 10^9$ five-champion benches shows that $94.30\%$ of ranking errors occur when top-two margin $\Delta(S) < 3\%$, whereas $\Delta(S) \in [3\%, 10\%)$ achieves $99.18\%$ hit and $\Delta(S) \ge 10\%$ achieves $100.0\%$. Second, in the $50{,}000$-draw champion-mean team-share simulation from Remark~2, damage-aligned picks achieve $22.82\%$ mean share---matching the $22.83\%$ oracle---and exceed $25\%$ simulated share in $15.02\%$ of drafts versus $7.21\%$ for win-rate guides, a $2.08\times$ gain.

\subsection{Stage 2a: Collaborative Synergy Prediction, Rank Ablation, and Cold-Start Generalization}
\label{sec:exp1}
Table~\ref{tab:exp1} presents three complementary 5-fold cross-validation audits on the $22{,}911$ valid champion--augment pairs evaluated on reliable pairs with $n \ge 50$: standard random pair splits with fold Mean $\pm$ SD in Panel~A, full 5-fold residual rank ablation for $d \in \{0,2,4,8,12,16\}$ at moderate regularization $\lambda_{uv}=20$ with Frobenius norms in Panel~B, and strict cold-start splits holding out $20\%$ unseen champions or $20\%$ unseen augments per fold in Panel~C.

\begin{table}[t]
\centering
\caption{Stage~2a 5-Fold Cross-Validation on 22,911 Pairs with $n \ge 50$, Residual Rank Ablation, and Cold-Start Generalization}
\label{tab:exp1}
\footnotesize
\setlength{\tabcolsep}{2.3pt}
\renewcommand{\arraystretch}{1.10}
\resizebox{\columnwidth}{!}{%
\begin{tabular}{@{}lcccc@{}}
\toprule
\multicolumn{5}{@{}l}{\textbf{A. Standard 5-Fold Pair CV (Mean $\pm$ SD across 5 folds)}} \\
\textbf{Model} & \textbf{RMSE} & \textbf{MAE} & \textbf{NDCG@5} & \textbf{Menu-3 Hit} \\
\midrule
Popularity-Proxy & $4.641\!\pm\!.086$ & $3.536\!\pm\!.059$ & $0.7680$ & $42.48\%\!\pm\!.39\%$ \\
Global-Aug-Mean & $4.495\!\pm\!.103$ & $3.363\!\pm\!.070$ & $0.8063$ & $50.59\%\!\pm\!1.06\%$ \\
Additive-EB & $4.498\!\pm\!.101$ & $3.370\!\pm\!.073$ & $0.8063$ & $50.59\%\!\pm\!1.06\%$ \\
Pure-WMF ($d=4$) & $4.498\!\pm\!.101$ & $3.370\!\pm\!.073$ & $0.8063$ & $50.59\%\!\pm\!1.06\%$ \\
\textbf{Mech-Bilinear-Ridge} & $4.430\!\pm\!.100$ & $3.335\!\pm\!.068$ & $0.8105$ & $50.92\%\!\pm\!1.18\%$ \\
\textbf{Mech-WMF ($d\!=\!2,\lambda\!=\!20$)} & $\mathbf{4.388\!\pm\!.099}$ & $\mathbf{3.307\!\pm\!.068}$ & $\mathbf{0.8151}$ & $\mathbf{51.58\%\!\pm\!1.14\%}$ \\
\midrule
\multicolumn{5}{@{}l}{\textbf{B. Full 5-Fold Residual Rank Ablation on Mech-Bilinear ($\lambda_{uv}\!=\!20$)}} \\
\textbf{Rank $d$} & \textbf{RMSE} & \textbf{NDCG@5} & \textbf{Menu-3} & \textbf{$\|\mathbf{U}\|_F / \|\mathbf{V}\|_F$} \\
\midrule
$d=0$ (Bilinear Only) & $4.430\!\pm\!.100$ & $0.8105$ & $50.92\%$ & $0.00 / 0.00$ \\
$d=2$ (Best RMSE) & $\mathbf{4.388\!\pm\!.099}$ & $\mathbf{0.8151}$ & $51.58\%$ & $15.32 / 15.31$ \\
$d=4$ (Best Menu-3) & $4.391\!\pm\!.106$ & $0.8145$ & $\mathbf{51.74\%}$ & $20.69 / 20.69$ \\
$d=8$ & $4.444\!\pm\!.105$ & $0.8094$ & $50.86\%$ & $27.36 / 27.37$ \\
$d=12$ & $4.486\!\pm\!.101$ & $0.8084$ & $50.31\%$ & $31.98 / 31.98$ \\
$d=16$ & $4.523\!\pm\!.088$ & $0.8064$ & $49.79\%$ & $35.42 / 35.42$ \\
\midrule
\multicolumn{5}{@{}l}{\textbf{C. Cold-Start 5-Fold CV: 20\% Unseen Champions or 20\% Unseen Augments}} \\
\textbf{Split / Model} & \textbf{RMSE} & \textbf{$\rho_{\text{all}}$} & \textbf{NDCG@5} & \textbf{Menu-3 Hit} \\
\midrule
Unseen Champs: Global Mean & $4.495\!\pm\!.154$ & $0.388$ & $0.7606$ & $50.54\%$ \\
Unseen Champs: \textbf{Mech-Bilinear} & $\mathbf{4.431\!\pm\!.148}$ & $\mathbf{0.397}$ & $\mathbf{0.7655}$ & $\mathbf{50.88\%}$ \\
Unseen Augs: Global Mean & $4.896\!\pm\!.205$ & $0.000$ & $0.6819$ & $33.38\%$ \\
Unseen Augs: \textbf{Mech-Bilinear} & $\mathbf{4.830\!\pm\!.180}$ & $\mathbf{0.090}$ & $\mathbf{0.7173}$ & $\mathbf{37.85\%}$ \\
\bottomrule
\end{tabular}%
}
\end{table}

Table~\ref{tab:exp1} resolves the exact predictive value of domain mechanisms versus residual latent factors. First, \textsc{Mech-Bilinear-Ridge} outperforms \textsc{Global-Aug-Mean} with strong statistical significance across $18{,}659$ reliable out-of-fold pairs, achieving paired MAE $t = 5.01$ and $p = 5.6 \times 10^{-7}$; against \textsc{Additive-EB}, $t = 7.18$ with $p = 7.1 \times 10^{-13}$, and against \textsc{Popularity-Proxy}, $t = 14.91$ with $p = 5.5 \times 10^{-50}$. Menu-3 hit rate rises by $+0.33$ percentage points over global mean and $+8.44$ percentage points over popularity. Second, Panel~B reveals a clean U-shaped bias--variance curve for residual latent factors: while excessive regularization at $\lambda_{uv}=180$ collapses $\|\mathbf{U}\|_F = \|\mathbf{V}\|_F = 0.00$, moderate regularization at $\lambda_{uv}=20$ extracts genuine residual synergy at $d=2$---reaching RMSE $4.388$, NDCG@5 $0.8151$, and Menu-3 $51.58\%$---and at $d=4$ with Menu-3 $51.74\%$, before overfitting at $d \ge 8$. Third, Panel~C shows why we retain parsimonious \textsc{Mech-Bilinear-Ridge} as our production Stage~2a backbone: on newly introduced \textit{unseen augments}, global means collapse to random chance at $33.38\%$ Menu-3 and $\rho=0.000$, whereas mechanism-informed bilinear interactions recover $37.85\%$ Menu-3, a $+4.47$ percentage-point gain, and lift NDCG@5 from $0.6819$ to $0.7173$ with zero historical augment matches.

\subsection{Stage 2b: Cross-Champion Real-Damage Prediction and Sensitivity Analysis}
\begin{figure*}[t]
    \centering
    \includegraphics[width=0.96\textwidth]{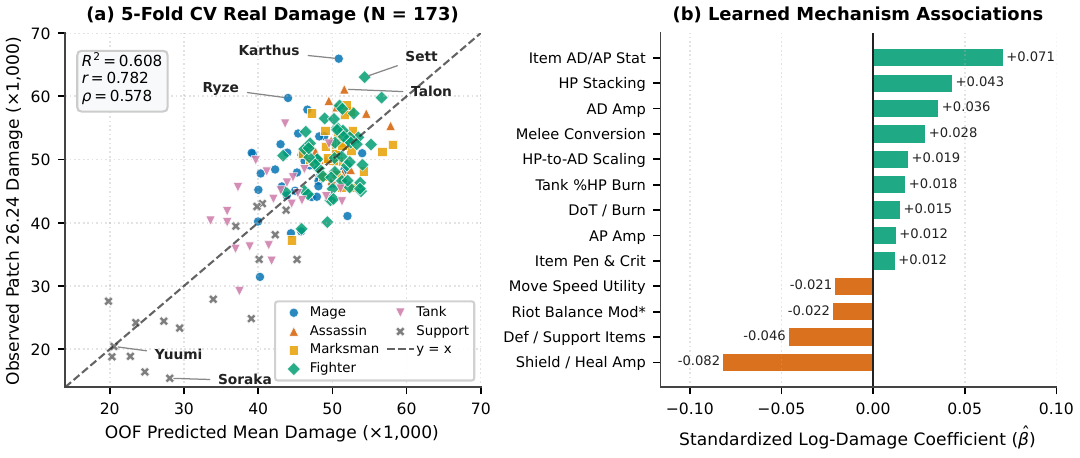}
    \caption{Cross-champion aggregate validation on real Patch~26.24 mean damage across $N=173$ champions. Left: Out-of-fold 5-fold CV predictions with $R^2=0.608$, $r=0.782$, and $\rho=0.578$ track realized damage from low-damage enchanters such as Soraka and Yuumi to top carries such as Karthus, Sett, Talon, and Ryze. Right: Learned standardized log-damage associations from Eq.~\eqref{eq:assoc} separate offensive mechanisms in green from defensive profiles in vermilion; Riot's ARAM balance modifier carries a negative sign of $-0.022$ due to developer reverse-causality nerfing top damage dealers.}
    \label{fig:validation}
\end{figure*}

Table~\ref{tab:exp2} and Fig.~\ref{fig:validation} present strict 5-fold cross-validation predicting realized Patch~26.24 champion mean damage $D_h$ across all $N=173$ champions, reporting pooled out-of-fold metrics together with fold-level standard deviations.

\begin{table}[t]
\centering
\caption{5-Fold Cross-Validation Predicting Real Patch~26.24 Champion Mean Damage $D_h$ Across All $N=173$ Champions}
\label{tab:exp2}
\footnotesize
\setlength{\tabcolsep}{3.0pt}
\renewcommand{\arraystretch}{1.12}
\resizebox{\columnwidth}{!}{%
\begin{tabular}{@{}lccccc@{}}
\toprule
\textbf{Feature Representation} & \textbf{$R^2 \pm$ SD} & \textbf{$r$} & \textbf{$\rho$} & \textbf{MAE} & \textbf{RMSE} \\
\midrule
Role-Only Baseline & $0.357\!\pm\!.278$ & $0.607$ & $0.460$ & 5,395 & 7,157 \\
Kit + ARAM Balance Mod & $0.323\!\pm\!.200$ & $0.579$ & $0.454$ & 5,585 & 7,344 \\
Multi-Stage Combat Proxy & $0.395\!\pm\!.324$ & $0.647$ & $0.494$ & 5,539 & 6,944 \\
Mechanism + Item Profile & $0.602\!\pm\!.174$ & $0.778$ & $0.570$ & 4,554 & 5,634 \\
\textbf{Full Aggregate-Sup.\ (Ours)} & $\mathbf{0.608\!\pm\!.162}$ & $\mathbf{0.782}$ & $\mathbf{0.578}$ & \textbf{4,511} & \textbf{5,585} \\
\bottomrule
\end{tabular}%
}
\end{table}

Static role labels explain $R^2=0.357$ of cross-champion damage variance; adding our Lv8/12/16 progressive combat proxy lifts $R^2$ to $0.395$ with $r=0.647$ and changes optimal Top-3 build order for $6$ of $168$ champions, or $3.6\%$, relative to fixed-Lv18 evaluation. Incorporating champion mechanism profiles and build-weighted item densities jumps performance to \textbf{$R^2=0.608 \pm 0.162$}, with $r=0.782$, $\rho=0.578$, and MAE $= 4{,}511$.

Fig.~\ref{fig:validation}(b) reports the learned standardized log-damage coefficients $\hat{\boldsymbol{\beta}}$. Offensive item stats at $+0.071$, HP-stacking juggernaut scaling at $+0.043$, AD amp at $+0.036$, melee conversion at $+0.028$, HP-to-AD scaling at $+0.019$, tank \%HP burn at $+0.018$, DoT/burn at $+0.015$, AP amp at $+0.012$, and penetration/crit at $+0.012$ show positive cross-champion associations, whereas shield/heal amp at $-0.082$, defensive/support itemization at $-0.046$, and utility movement speed at $-0.021$ show strongly negative associations. Riot's ARAM balance modifier carries a negative association of $-0.022$, reflecting reverse-causality as developers nerf high-damage outliers. Consistent with Remark~1, these coefficients capture cross-champion patterns partially confounded by class identity, such as mages versus enchanters, and serve as structured weights in Eq.~\eqref{eq:sdmg} rather than causal effect estimates.

\textbf{Weight and Stage Sensitivity Analysis.} Because Eq.~\eqref{eq:sdmg} and Eq.~\eqref{eq:prog} involve explicit scalar weights, we audit ranking stability across all $173$ champions. Perturbing each of $(w_{\text{align}}, w_{\text{dval}}, w_{\text{def}}, w_{\text{viab}}) = (0.55, 0.45, 0.85, 0.55)$ independently by $\pm 25\%$ preserves mean within-champion Spearman rank correlation $\rho \in [0.9943, 0.9997]$, Top-$10\%$ S-tier Jaccard similarity between $0.820$ and $0.979$, and exact Prismatic Top-1 agreement between $83.8\%$ and $100.0\%$. Even replacing all four weights with equal values of $0.50$ retains $\rho = 0.9971$, Jaccard $= 0.878$, and $91.3\%$ Prismatic Top-1 agreement. Removing viability calibration entirely by setting $w_{\text{viab}}=0$ lowers $\rho$ to $0.9176$ and Jaccard to $0.716$, confirming that mild viability regularization plays a meaningful stabilizing role without dominating mechanism alignment. For Stage~2 progressive combat weights, testing uniform $1/3$ weights, late-tilted $0.25/0.30/0.45$ weights, and early-tilted $0.40/0.35/0.25$ weights preserves identical Top-3 build order for $98.8\%$, $98.2\%$, and $95.8\%$ of the $168$ multi-build champions, respectively.

\subsection{Stage 3: Same-Budget Reroll DP Verification and Unified Pareto Frontier}
\label{sec:exp3}
\begin{figure*}[t]
    \centering
    \includegraphics[width=0.96\textwidth]{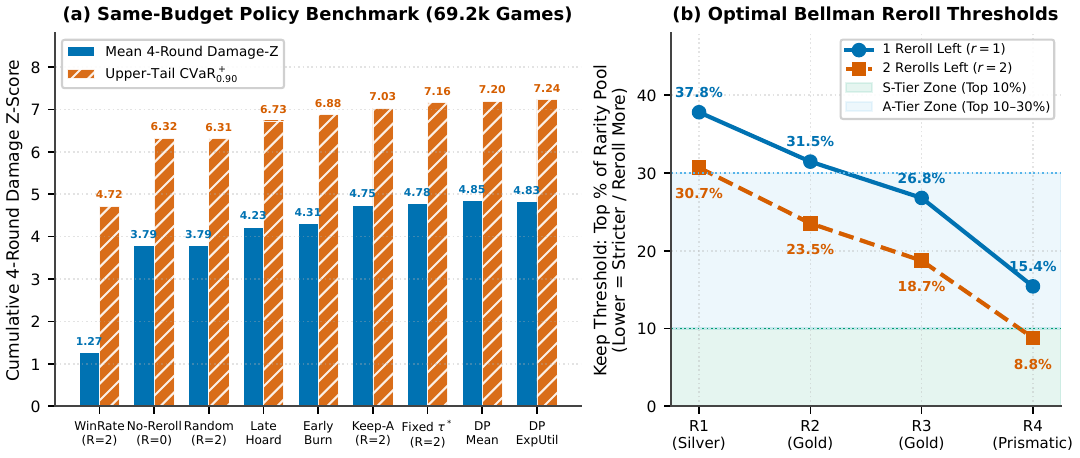}
    \caption{Sequential 4-round augment optimization under the unified additive objective. Left: Comparing same-budget heuristics across $69{,}200$ paired games isolates the value of reroll timing---random rerolling yields zero gain at $+3.79$, simple heuristics reach $+4.23$ to $+4.78$, and exact Bellman DP reaches $+4.85$ for \textsc{DP-Mean} and $+7.24$ $\cvar$ for \textsc{DP-ExpUtil}. Right: Optimal monotone keep thresholds tighten sharply across rounds, instructing players to conserve rerolls for Prismatic S-tier spikes.}
    \label{fig:dp}
\end{figure*}

We benchmark $11$ policies, including six \textbf{same-budget damage-aware heuristics} with $R=2$ rerolls, over $69{,}200$ paired Monte Carlo 4-round games per policy---$400$ episodes across $173$ champions and five rarity schedules---under the clean additive objective $\sum_{t=1}^4 Z^{\text{dmg}}_{h,a_t}$. We emphasize that this simulation verifies \textit{sequential optimizer effectiveness under our learned scoring model $Z^{\text{dmg}}$} rather than live match-level damage outcomes. Table~\ref{tab:exp3} and Fig.~\ref{fig:dp} summarize Mean Damage-Z with across-champion SD, upper-tail $\cvar$, P90, and Mean Win-Rate Z-score.

\begin{table}[t]
\centering
\caption{4-Round Augment Policy Benchmark Across All 173 Champions over 69,200 Paired Games per Policy on Unified Additive Objective $\sum_{t=1}^4 Z^{\text{dmg}}_{h,a_t}$}
\label{tab:exp3}
\footnotesize
\setlength{\tabcolsep}{2.4pt}
\renewcommand{\arraystretch}{1.10}
\resizebox{\columnwidth}{!}{%
\begin{tabular}{@{}lccccc@{}}
\toprule
\textbf{Policy} & \textbf{$R$} & \textbf{Mean Dmg $\pm$ SD} & \textbf{$\cvar$} & \textbf{P90} & \textbf{WR-Z} \\
\midrule
Popularity-Greedy & $0$ & $+1.136\!\pm\!.636$ & $+4.573$ & $+3.712$ & $+1.133$ \\
WinRate-Greedy & $2$ & $+1.267\!\pm\!.661$ & $+4.716$ & $+3.888$ & $+4.695$ \\
Static-SABC (Rand.\ Tie) & $0$ & $+3.540\!\pm\!.287$ & $+6.191$ & $+5.495$ & $+0.741$ \\
Ordered-Dmg (No Reroll) & $0$ & $+3.788\!\pm\!.291$ & $+6.321$ & $+5.626$ & $+0.782$ \\
\midrule
Random-Reroll & $2$ & $+3.786\!\pm\!.283$ & $+6.308$ & $+5.621$ & $+0.769$ \\
Late-Hoard (Save for R4) & $2$ & $+4.225\!\pm\!.317$ & $+6.726$ & $+6.077$ & $+0.880$ \\
Early-Burn (Spend R1--2) & $2$ & $+4.312\!\pm\!.377$ & $+6.881$ & $+6.225$ & $+0.918$ \\
Keep-A-Rule (Reroll $<$ A) & $2$ & $+4.748\!\pm\!.452$ & $+7.028$ & $+6.435$ & $+0.994$ \\
Fixed-Threshold ($\tau^\star\!=\!0.70$) & $2$ & $+4.778\!\pm\!.469$ & $+7.158$ & $+6.590$ & $+0.980$ \\
\midrule
\textbf{Ours-DP-Mean ($\eta\!=\!0$)} & $2$ & $\mathbf{+4.853\!\pm\!.462}$ & $+7.196$ & $+6.631$ & $+1.004$ \\
\textbf{Ours-DP-ExpUtil ($\eta\!=\!0.65$)} & $2$ & $+4.831\!\pm\!.457$ & $\mathbf{+7.236}$ & $\mathbf{+6.674}$ & $+0.999$ \\
\bottomrule
\end{tabular}%
}
\end{table}

Four clean optimization insights emerge from Table~\ref{tab:exp3}:
\begin{enumerate}
    \item \textbf{Within-Tier Ordering Adds Free Value.} Ranking continuously inside S/A/B/C tiers lifts no-reroll Damage-Z from $+3.540$ to $+3.788$, a $+0.248$ SD gain at zero reroll cost.
    \item \textbf{Isolating Reroll Value vs.\ Allocation Intelligence.} Spending $R=2$ rerolls blindly on random rounds via \textsc{Random-Reroll} yields $+3.786$, giving \textit{zero} gain over no-reroll at $+3.788$ because overwriting good menus offsets redrawing weak ones. Na\"ive hoarding with \textsc{Late-Hoard} at $+4.225$ and front-loading with \textsc{Early-Burn} at $+4.312$ capture roughly half the available resource lift, while simple threshold heuristics---namely \textsc{Keep-A-Rule} at $+4.748$ and globally tuned \textsc{Fixed-Threshold} at $\tau^\star=0.70$ reaching $+4.778$---capture most of it. Exact state-dependent Bellman DP via \textsc{DP-Mean} reaches $+4.853$, closely tracking the exact analytical expectation $V_0(2) = 4.889$, and adds a further $+0.075$ SD over the best static threshold and $+0.105$ SD over \textsc{Keep-A-Rule}.
    \item \textbf{Risk-Seeking Exponential Utility Boosts Upper-Tail $\cvar$.} \textsc{DP-ExpUtil} at $\eta=0.65$ achieves the highest upper-tail ceiling with $\cvar = +7.236$ and P90 $= +6.674$, outperforming \textsc{Fixed-Threshold} by $+0.078$ $\cvar$ and \textsc{Keep-A-Rule} by $+0.208$ while trading only $-0.021$ SD in mean score relative to \textsc{DP-Mean}.
    \item \textbf{Simple Monotone Keep Rules.} As shown in Fig.~\ref{fig:dp}(b) for the canonical Silver$\to$Gold$\to$Gold$\to$Prismatic schedule with $r=2$ rerolls left, \textsc{DP-Mean} keeps any Top-$30.7\%$ offer with $z \ge +0.50$ in R1 Silver, Top-$23.5\%$ with $z \ge +0.72$ in R2 Gold, Top-$18.7\%$ with $z \ge +0.89$ in R3 Gold, and demands an S-tier Top-$8.8\%$ spike with $z \ge +1.35$ in R4 Prismatic. With $r=1$ reroll left, thresholds relax to Top~$37.8\%$, $31.5\%$, $26.8\%$, and $15.4\%$.
\end{enumerate}

\begin{figure*}[t]
    \centering
    \includegraphics[width=0.96\textwidth]{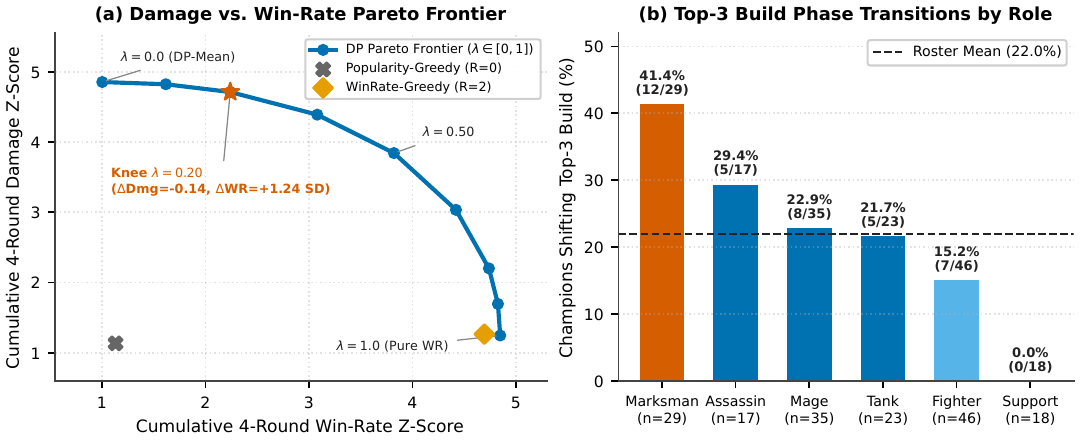}
    \caption{Unified multi-objective trade-offs and build--augment coupling. Left: The 4-round DP Pareto frontier, evaluated identically to Table~\ref{tab:exp3} so that $\lambda=0.0$ equals \textsc{DP-Mean} at $+4.85$ Dmg-Z, strictly dominates popularity and win-rate baselines; the knee at $\lambda=0.20$ gains $\Delta\text{WR}=+1.24$ SD for only $\Delta\text{Dmg}=-0.14$ SD. Right: Class-stratified optimal Top-3 build phase-transition rates when acquiring a top S-tier Prismatic augment, affecting $22.0\%$ of champions overall and peaking at $41.4\%$ for marksmen.}
    \label{fig:pareto}
\end{figure*}

\textbf{Unified Damage-vs.-Win-Rate Pareto Frontier.} Fig.~\ref{fig:pareto}(a) evaluates Eq.~\eqref{eq:pareto} across $\lambda \in [0,1]$ using the \textit{exact same} simulator, schedule mixture, and additive objective as Table~\ref{tab:exp3}. Consequently, the pure-damage endpoint $\lambda=0.0$ matches Table~\ref{tab:exp3}'s \textsc{DP-Mean} identically at $+4.853$ Dmg-Z and $+1.004$ WR-Z. Both \textsc{Popularity-Greedy}, at $+1.133$ WR-Z and $+1.136$ Dmg-Z, and \textsc{WinRate-Greedy}, at $+4.695$ WR-Z and $+1.267$ Dmg-Z, lie strictly inside the frontier. Rather than taking scale-dependent ratios of Z-scores, we quantify the Pareto knee at \textbf{$\lambda=0.20$} via direct standard-deviation differences: players sacrifice only \textbf{$\Delta\text{Dmg} = -0.142$ SD}, dropping from $+4.853$ to $+4.711$, to gain \textbf{$\Delta\text{WR} = +1.236$ SD}, rising from $+1.004$ to $+2.240$, a nearly $9:1$ win-rate-to-damage exchange ratio.

\subsection{Augment-Conditioned Top-3 Build Phase Transitions and Case Studies}
Evaluating augment-conditioned progressive combat scoring across all $168$ multi-build champions shows that \textbf{$37$ of $168$ champions, or $22.0\%$, shift their optimal ordered Top-3 build} upon acquiring a top S-tier Prismatic augment, as summarized in Fig.~\ref{fig:pareto}(b). Sensitivity varies sharply by class: \textbf{Marksmen exhibit a $41.4\%$ transition rate} across $12$ of $29$ champions, followed by Assassins at $29.4\%$, Mages at $22.9\%$, Tanks at $21.7\%$, Fighters at $15.2\%$, and Supports at $0.0\%$.

\begin{table*}[t]
\centering
\caption{Worked Practical Recommendations Across Archetypes: Ordered Top-3 Core Items, Top S-Tier Augments, and Augment-Conditioned Build Phase Transitions}
\label{tab:cases}
\footnotesize
\setlength{\tabcolsep}{4.0pt}
\renewcommand{\arraystretch}{1.14}
\resizebox{\textwidth}{!}{%
\begin{tabular}{@{}l r l l l@{}}
\toprule
\textbf{Champion} & \textbf{Dmg} & \textbf{Base Ordered Top-3 Core Items ($1 \to 2 \to 3$)} & \textbf{Top S-Tier Augments (Prismatic / Gold)} & \textbf{S-Augment Build Phase Transition} \\
\midrule
Karthus & 65,942 & Blackfire Torch $\to$ Rabadon's $\to$ Liandry's & Biggest Snowball ($+2.81$), Jeweled Gauntlet ($+2.46$) & Core Burn+AP invariant \\
Sett & 63,030 & Titanic Hydra $\to$ Heartsteel $\to$ Overlord's & Mad Scientist ($+3.05$), Goliath ($+2.61$) & HP-stacking core invariant \\
Ryze & 59,728 & Seraph's $\to$ Rod of Ages $\to$ Winter's Approach & Mad Scientist ($+3.10$), Goliath ($+2.41$) & Mana/HP bruiser core invariant \\
Ezreal & 53,955 & Muramana $\to$ Trinity Force $\to$ Endless Hunger & Jeweled Gauntlet ($+2.13$), Bread \& Butter ($+2.34$) & \textbf{Shifts $\to$ Hextech Gunblade $\to$ Lich Bane $\to$ Shadowflame} \\
Fizz & 48,074 & Lich Bane $\to$ Zhonya's $\to$ Rabadon's & Biggest Snowball ($+2.62$), Back to Basics ($+1.91$) & \textbf{On Jeweled Gauntlet $\to$ swaps Zhonya's for Shadowflame} \\
Graves & 54,553 & Hubris $\to$ Lord Dominik's $\to$ Infinity Edge & Biggest Snowball ($+2.64$), Jeweled Gauntlet ($+2.36$) & \textbf{On Jeweled Gauntlet $\to$ swaps Hubris for Collector} \\
\bottomrule
\end{tabular}%
}
\end{table*}

Table~\ref{tab:cases} and Fig.~\ref{fig:game_item}(B) showcase concrete archetypes. Baseline top-damage carries such as Karthus, Sett, and Ryze maintain stable builds aligned with their S-tier augments, whereas \textit{Jeweled Gauntlet} triggers mechanically interpretable phase transitions: Ezreal pivots from an AD spellblade core of \textit{Muramana} and \textit{Trinity Force} to full AP spell-crit with \textit{Hextech Gunblade}, \textit{Lich Bane}, and \textit{Shadowflame}; Fizz replaces defensive \textit{Zhonya's Hourglass} with crit-amplifying \textit{Shadowflame}; and Graves swaps flat-lethality \textit{Hubris} for crit-enabled \textit{The Collector}.

\section{Practical Deployment, Observability Scope, and Reproducibility}
\label{sec:scope}

\textbf{Real-Time Practical Tooling.} The complete framework is packaged into a sub-second command-line advisor, \texttt{cli\_advisor.py}, operating on frozen JSON tables and complemented by an icon-indexed Top-15 quick-reference sheet in Fig.~\ref{fig:appendix_top15}. Given a live bench and optional allies via \texttt{pick {-}{-}bench brand caitlyn ahri jinx lux {-}{-}allies thresh lulu malphite vi}, Stage~1 ranks the bench with expected team share---$26.56\%$ for Brand, $+4.92\%$ ahead of Caitlyn---outputs ordered Top-3 core items \textit{Malignance} $\to$ \textit{Liandry's Torment} $\to$ \textit{Shadowflame}, and lists Brand's S/A/B/C augments by rarity. During an active round via \texttt{menu {-}{-}hero brand {-}{-}round 4 {-}{-}rarity Prismatic {-}{-}rerolls 2 {-}{-}offers 1048 1045 1088}, visualized in Fig.~\ref{fig:game_augment}, Stage~3 ranks \textit{Jeweled Gauntlet} as S~\#2 at $z=+2.10$, \textit{Infernal Conduit} as A~\#2 at $z=+1.08$, and \textit{Ultimate Revolution} as C~\#7 at $z=-0.14$, then issues an instant Bellman \textsc{Keep} verdict because $+2.10 \ge +1.35$.

\textbf{Limitations and Scope.} Three boundaries warrant explicit note. First, per Remark~1, aggregate public telemetry cannot identify within-champion causal augment damage lifts; validating real-world match damage gains requires future match-level replay logs or randomized in-game player trials. Second, our Stage~3 DP simulation verifies optimizer performance under the learned objective $Z^{\text{dmg}}$ and assumes independent fresh draws on rerolls, omitting rare within-game duplicate-exclusion coupling across consecutive rerolls whose empirical effect is bounded by the $0.036$-SD gap between exact $V_0(2)=4.889$ and simulated $+4.853$. Third, patch balance updates shift champion and augment distributions over time, requiring periodic re-estimation of Eqs.~\eqref{eq:twopatch}--\eqref{eq:bellman}.

\textbf{Reproducibility, Assets, and AI-Assistance Statement.} All frozen JSON snapshots in \texttt{data\_frozen/}, experiment scripts \texttt{src/01}--\texttt{08}, figure generators, and \texttt{cli\_advisor.py} reproduce every table and figure deterministically. Champion portraits, item icons, and augment icons are static game-client assets of \textit{League of Legends}, \copyright~Riot Games, included solely for non-commercial academic illustration; authors should verify asset redistribution preferences prior to archival publication. In accordance with arXiv moderation policy, large language model assistance was used during code refactoring, statistical verification scripting, and manuscript editing; all experimental outputs, mathematical formulations, and claims were independently verified by executing the reproducible codebase on the frozen telemetry archive.

\section{Conclusion}

We presented a reproducible, mechanism-informed decision-support framework for damage-oriented play in \textit{League of Legends} ARAM: Mayhem strictly within the public aggregate observability boundary. Preserving the practical three-stage workflow---selecting from an $n$-champion bench, buying ordered Top-3 core items, and drafting augments via ordered S/A/B/C tiers with reroll control---our study demonstrates $+14.33\%$ Stage~1 damage lift over win-rate guides via objective alignment, statistically significant and cold-start-capable Stage~2a synergy prediction via \textsc{Mech-Bilinear-Ridge}, $R^2=0.608$ cross-champion real-damage explanation with robust weight and stage sensitivity at Stage~2b, $22.0\%$ augment-driven Top-3 build phase transitions, and state-dependent Stage~3 Bellman DP and risk-seeking exponential-utility policies that consistently outperform same-budget heuristics on a unified Pareto-consistent objective.

\bibliographystyle{IEEEtran}
\bibliography{references}

\clearpage
\onecolumn
\renewcommand{\topfraction}{0.95}
\renewcommand{\bottomfraction}{0.95}
\renewcommand{\textfraction}{0.05}
\section*{Appendix: Top-15 Damage-Contest Champion Quick-Reference Sheet}

\begin{figure}[!hb]
    \centering
    \includegraphics[width=0.86\textwidth]{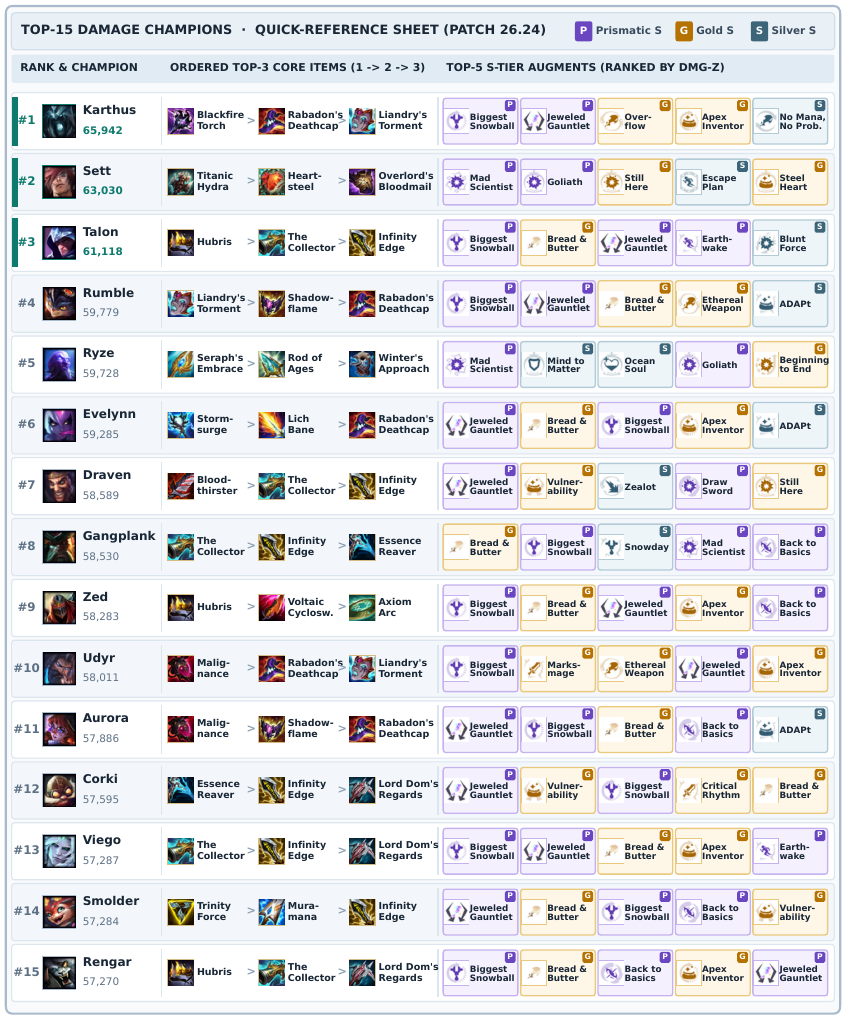}
    \caption{Icon-indexed quick-reference sheet for the Top-15 highest-damage champions in Patch~26.24, one champion per row. Each entry shows the champion's portrait and Patch~26.24 mean damage, ordered Top-3 core items $1 \to 2 \to 3$, and Top-5 S-tier augments color-coded by rarity pool: \textbf{P} for Prismatic, \textbf{G} for Gold, and \textbf{S} for Silver.}
    \label{fig:appendix_top15}
\end{figure}

To facilitate immediate in-game use in ARAM: Mayhem damage contests, Fig.~\ref{fig:appendix_top15} compiles a single-page icon-indexed quick-reference sheet for the Top-15 highest-damage champions in Patch~26.24, ranked by observed mean champion damage $D_h$. Each row lists one champion together with its Stage~2 ordered Top-3 core items scored over Lv8/12/16 progressive combat curves via Eq.~\eqref{eq:prog}, alongside its top five Stage~3 S-tier augments ranked by mechanism-informed damage Z-score via Eq.~\eqref{eq:sdmg} across Prismatic \textbf{P}, Gold \textbf{G}, and Silver \textbf{S} pools.

\end{document}